\documentclass[11pt, a4paper, onecolumn]{article}

\usepackage[english]{babel}
\usepackage[T1]{fontenc}
\usepackage[utf8]{inputenc}

\usepackage{amsmath}

\usepackage{newtxtext,newtxmath}
\usepackage{microtype}
\usepackage[margin=2.5cm]{geometry}

\usepackage{siunitx}

\usepackage{graphicx}
\usepackage{placeins}              
\usepackage{caption}
\usepackage{subcaption}
\usepackage{booktabs}
\usepackage{multirow}
\usepackage{enumitem}

\usepackage{chemfig}

\usepackage[dvipsnames]{xcolor}

\usepackage{authblk}
\usepackage{orcidlink}

\usepackage[nohyperlinks]{acronym}

\acrodef{DAIMON}{Domain Adapted Invariant Molecular Observables Network}
\acrodef{DA}{domain adaptation}
\acrodef{DANN}{domain-adversarial neural network}
\acrodef{GRL}{gradient reversal layer}

\acrodef{ML}{machine learning}
\acrodef{NN}{neural network}
\acrodef{GNN}{graph neural network}
\acrodef{MPNN}{message passing neural network}
\acrodef{MLP}{multi-layer perceptron}
\acrodef{SGD}{stochastic gradient descent}
\acrodef{ACE}{atomic cluster expansion}

\acrodef{CTI}{charge transfer integral}
\acrodef{HOMO}{highest occupied molecular orbital}
\acrodef{LUMO}{lowest unoccupied molecular orbital}
\acrodef{RM1}{Recife Model 1}
\acrodef{AM1}{Austin Model 1}
\acrodef{DIPRO}{dimer projection}
\acrodef{DNTT}{dinaphtho[2,3-\textit{b}:2',3'-\textit{f}]thieno[3,2-\textit{b}]thiophene}
\acrodef{PAH}{polycyclic aromatic hydrocarbon}

\acrodef{rMD17}{revised MD17}
\acrodef{MAE}{mean absolute error}

\usepackage[numbers,sort&compress,super]{natbib}

\usepackage{hyperref}
\hypersetup{colorlinks=true, allcolors=blue}
\usepackage{cleveref}

\title{DAIMON: label-free transfer learning for interatomic potentials and electronic couplings across chemical spaces }
\author[1]{Neel Misciasci\,\orcidlink{0009-0000-0711-7023}}
\author[1]{Lars van Dorp\,\orcidlink{0009-0008-4512-023X}}
\author[2]{Andreas Triantafyllopoulos\,\orcidlink{0000-0001-8338-617X}}
\author[1]{Ioannis Kouroudis\,\orcidlink{0000-0001-9759-6696}\thanks{Corresponding author: \href{mailto:ioannis.kouroudis@tum.de}{ioannis.kouroudis@tum.de}}}

\affil[1]{Department of Electrical Engineering, Technical University of Munich}
\affil[2]{Technical University of Munich}

\date{}

\begin{document}

\maketitle
\begin{abstract}

Machine learning has driven much of the recent progress in materials science, from experimental characterization to in silico property prediction. A key limitation, however, is poor extrapolation beyond the training distribution. Most models are trained for a single task on a single dataset, while the few truly general models are highly complex and require vast training datasets. This strategy works for well-established materials but breaks down for novel ones, where data are scarce and behaviour may differ substantially from known systems. Here we present DAIMON (Domain Adapted Invariant Molecular Observables Network), a data-efficient framework that uses domain adaptation to learn domain-invariant molecular representations, enabling generalization to unseen molecules. We demonstrate DAIMON on two distinct tasks: charge transfer integral prediction and molecular energy and force prediction. In both, DAIMON significantly outperforms the equivalent unadapted network. Notably, the unadapted MACE baseline fails to generalize to unseen molecules, whereas DAIMON reduces its energy errors on them by up to an order of magnitude. This is of high significance because machine-learned interatomic potentials (MLIPs) are central to materials discovery, yet typically must be retrained for each new material family.

\end{abstract}

\section{Introduction}
Materials science has long relied on \ac{ML} \cite{mayr2022machine}. The ability of \acp{NN} to learn non-trivial correlations far in excess of what humans can decipher has significantly expedited both the understanding of material properties and material optimization and design.


Due to their intrinsic structure and properties, \acp{GNN} have been a significant help in predicting atomic properties. Since the time of their inception \cite{4700287}, they have integrated themselves deeply into chemical applications.
In \cite{kouroudis2025augur}, the authors used a combination of \acp{GNN} and Gaussian processes to predict the adsorption energy surface of various adsorption systems, and determine the optimal adsorption sites. 

Further, with the luxury of large datasets, more complex foundational models were developed. 

SchNet introduced continuous-filter convolutions that update atom-wise features using interatomic distances, yielding models that are invariant by construction but blind to angular information \cite{schutt2018schnet}. DimeNet addressed this by moving message passing from atoms to directed edges and incorporating bond angles through a joint radial-angular basis, giving explicit access to three-body correlations, though its features remained invariant scalars \cite{gasteiger2020directional}. NequIP replaced these scalar features with equivariant tensors (irreducible representations of O(3)) coupled via learnable tensor products with spherical harmonics, so that directional information is preserved throughout the network, which markedly improved data efficiency \cite{batzner20223}. MACE retained this equivariant framework but, drawing on the \ac{ACE}, constructs higher-order body-ordered features within each layer, capturing many-body interactions in just one or two message-passing steps and thereby improving both accuracy and computational efficiency  \cite{batatia2022mace}. 
This field, however, remains vibrant, with new foundational models outperforming the state of the art, such as \cite{qiao2020orbnet} and \cite{wood2026family}. 

Nevertheless, one issue that remains relatively unaddressed is that of transferability. The foundational models struggle when deployed outside their training dataset, while smaller models fail outright. Generalization, as a rule, remains a challenging task \cite{meredig2018can,loftis2021lattice,li2023critical,xiong2020evaluating,kouroudis2023utilizing}. Multiple fine-tuning techniques have been proposed to mitigate this issue.
It has been shown that earlier model layers carry more general information and therefore later layers are the only ones in need of adapting \cite{yosinski2014transferable}. 
In \cite{yamada2019predicting}, the authors propose the full freezing of the foundational model and the training of a small translation layer that adjusts the model latent space to the new task. The translation layer usually takes the form of a transformer because of its natural translational properties \cite{houlsby2019parameter,TAAG}. In \cite{kouroudis2026green} this idea was used to predict solubility parameters, adjusting DimeNet to predict diverse properties in a different chemical space. In \cite{kouroudis2026pythia}, the same idea was used to determine the effect of defects on the general adsorption properties of adsorbates. 
Further methods like \cite{hu2021lora,dettmers2023qlora,lora1,lora2} exist that train various lightweight approximations of the weight matrices to adjust the model to a new task or input space. Further, a whole family of methods revolves around efficient sampling to reduce data load on the models. Active learning frameworks aim at identifying data areas that inject the highest level of uncertainty in the model and strategically sample them \cite{mlip_active_1,mlip_active_2}. Building on this idea, Bayesian optimization has been used for the same purpose, adding an optimization scheme on top of the efficient model training \cite{bo1,bo2}. Both techniques have found wide use in materials science. 

Nevertheless, comparatively little effort has been devoted to making models general; instead, the field relies on fine-tuning existing foundational models, strategic sampling, or saturating models with large data quantities and expecting generalization as an emergent property. 
There exist, however, methods designed to specifically achieve this goal, namely a general model that can give accurate predictions even on unseen data far removed from the input dataset. Foremost among them is \ac{DA} \cite{farahani2021brief,ben2006analysis}. 
Its essential function is forcing a model's informative latent space to be invariant to the specific source the data come from. In this way, the model is forced to learn features that are invariant to the specifics of a chemical space, thus being steered towards generalized representations. This method has provided high value in areas such as image analysis and natural language processing \cite{da_other_1,farahani2021brief,da_other_3}, and it has begun to enter materials science, for example in microstructure analysis \cite{goetz2022addressing}, in out-of-distribution prediction of materials properties \cite{da1}, and, combined with active learning, in the discovery of oxygen evolution electrocatalysts \cite{ding2025leveraging}.

Several strategies have recently been proposed for out-of-distribution generalization in materials and molecular machine learning, but none addresses the setting considered here. In \cite{li2025out} the authors apply adversarial learning to crystal property prediction, yet their model operates on composition-based descriptor vectors rather than atomistic graphs, the adversarial component generates perturbed training samples rather than enforcing a domain-invariant representation, and the targeted variant still requires labeled samples from the target distribution. In \cite{cui2025online} the authors tackle distribution shift in MLIP through online test-time adaptation, updating the encoder on each incoming test structure via self-supervised objectives. This improves robustness during simulation but adds an optimization step to every inference call, adapts to individual configurations rather than to a new chemical family as a whole, and leaves the training-time representation unchanged.

 To the best of our knowledge, this is the first work to use domain-adversarial training to transfer quantum-chemical predictions, namely electronic couplings and molecular energies and forces, to chemically distinct molecules for which no labels are available, and the first to integrate it into an equivariant interatomic potential. Doing so is not a drop-in replacement of the pooled-embedding recipe: in a multi-layer equivariant architecture such as MACE, domain information is already encoded in the early interaction layers, so the adversarial signal has to be applied per atom and at every layer, with a training schedule that prevents the task and discriminator objectives from competing causing training collapse. The resulting framework, DAIMON, learns a representation that is invariant to specific molecules at training time, requires no target labels, and adds no cost at inference, since the discriminator is discarded after training. We demonstrate it on two tasks with different backbones: CTI prediction for a target molecule containing an element and a ring topology absent from the source data, and energy and force prediction on rMD17 with a MACE backbone, where the unadapted model fails on unseen molecules and DAIMON reduces its errors by up to an order of magnitude. Further, we show that for the rMD17 case even molecules fully absent from the training set, labeled or not, are well predicted with DAIMON, which points to a heightened chemical generalization.

\FloatBarrier
\section{Results}

\subsection{Charge Transfer Integral Prediction}
\begin{figure}[h!]
    \centering
    \includegraphics[width=1\linewidth]{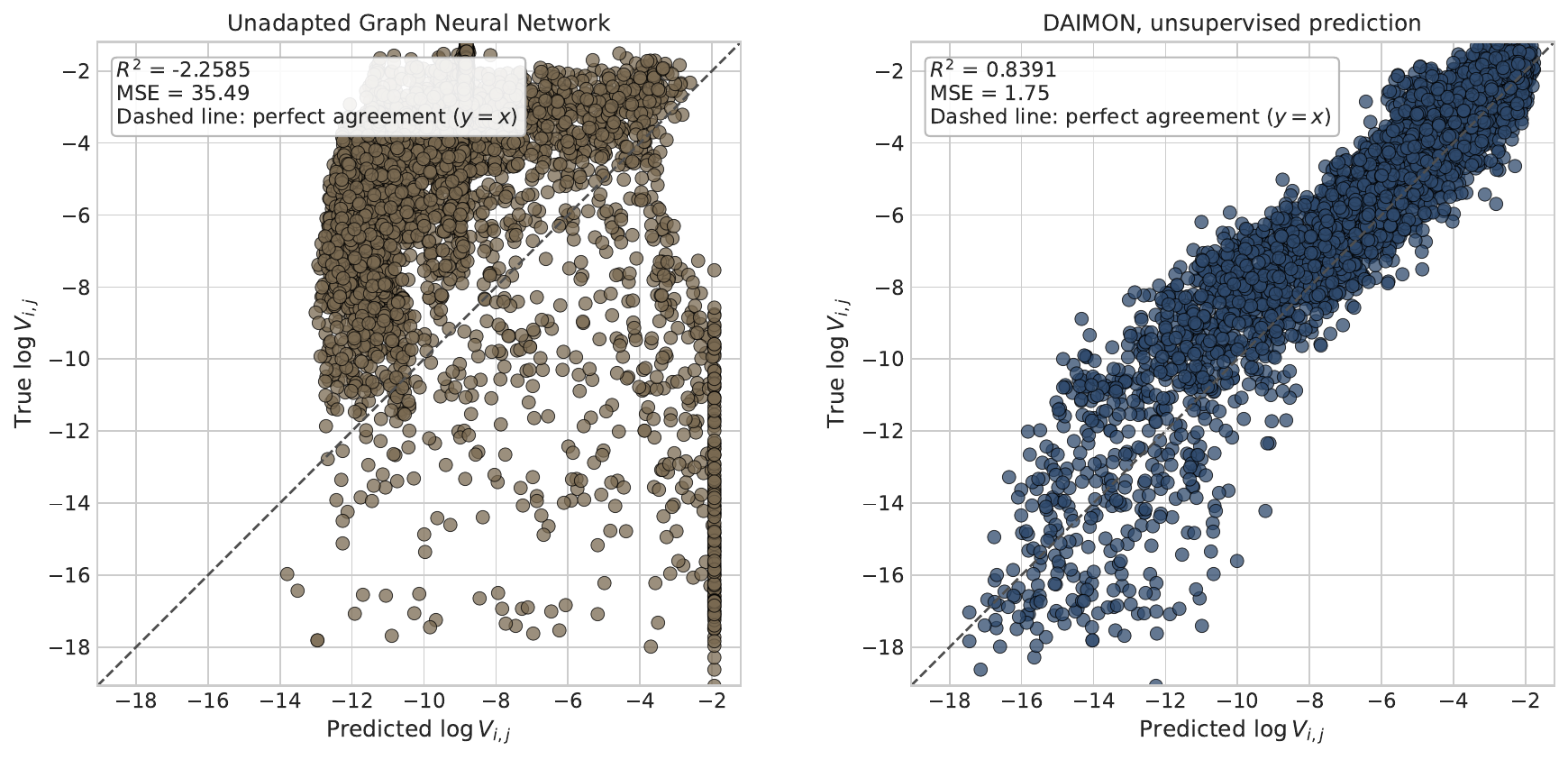}
    \caption{Predicted versus reference $\log_{10}|V_{ij}|$, where $V_{ij}$ is the \acs{CTI} (\cref{eq:cti_eff}) of a \acs{DNTT} dimer. Both models were trained with \acs{CTI} labels of pentacene and tetracene only; \acs{DAIMON} additionally saw the unlabeled \acs{DNTT} structures. Left: baseline \acs{GNN}; right: \acs{DAIMON}. The dashed line marks perfect agreement.}
    \label{fig:charge_transfer_integral_results}
\end{figure}

For the first case, we predict the \ac{CTI}, also called the electronic coupling, between pairs of neighboring molecules in organic semiconductor thin films.
In these materials, charge carriers are localized on individual molecules and move through the film by hopping from one molecule to the next. For a hole hopping between molecules $i$ and $j$, the \ac{CTI} is the matrix element of the electronic Hamiltonian of the dimer, $\hat{H}$, between the frontier orbitals of the two molecules,
\begin{equation}
    V_{ij} = \langle \phi_i | \hat{H} | \phi_j \rangle ,
    \label{eq:cti}
\end{equation}
where $\phi_i$ and $\phi_j$ are the \acp{HOMO} of molecules $i$ and $j$ (for electron transport, the \acp{LUMO} take their place). $V_{ij}$ therefore measures how strongly the charge-carrying orbitals of the two molecules interact. In Marcus theory, the rate of a hop from $i$ to $j$ is proportional to $|V_{ij}|^2$~\cite{marcus1993electron}, which makes $V_{ij}$ the key input of kinetic Monte Carlo simulations of charge transport.
There is no analytical expression for $V_{ij}$: it depends on the electronic structure of both molecules, decays roughly exponentially with their separation, and is highly sensitive to their relative orientation. Across a disordered thin film, $V_{ij}$ therefore spans many orders of magnitude, so, following \cite{rinderle2020machine}, we use $\log_{10}|V_{ij}|$ as the regression target. This is the quantity shown in \cref{fig:charge_transfer_integral_results}. There is extensive literature dedicated to predicting this property, such as \cite{ko2021general,wang2020artificial}.

The reference values are computed for dimers of neighboring molecules taken from simulated thin-film morphologies \cite{rinderle2020machine}. The monomer and dimer orbitals are obtained with the semiempirical \ac{RM1} method, a reparameterization of \ac{AM1} \cite{rocha2006rm1}, and $V_{ij}$ is evaluated with the \ac{DIPRO} method \cite{baumeier2010density}, which projects the dimer molecular orbitals onto the orbitals of the isolated monomers. Because the monomer orbitals are not orthogonal, the raw matrix element is corrected for their overlap $S_{ij} = \langle \phi_i | \phi_j \rangle$ by L\"owdin orthogonalization, which gives the effective coupling
\begin{equation}
    V_{ij}^{\text{eff}} = \frac{V_{ij} - \frac{1}{2}\left(e_i + e_j\right) S_{ij}}{1 - S_{ij}^2},
    \label{eq:cti_eff}
\end{equation}
where $e_i = \langle \phi_i | \hat{H} | \phi_i \rangle$ and $e_j = \langle \phi_j | \hat{H} | \phi_j \rangle$ are the site energies. In the following, $V_{ij}$ always denotes this effective coupling. A more detailed description of the systems and simulation methods can be found in \cite{rinderle2020machine}.

\begin{figure}[h!]
    \centering
    \begin{subfigure}[t]{0.3\textwidth}
        \centering
        \includegraphics[width=\textwidth]{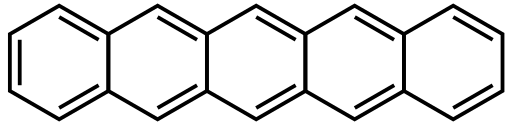}
        \caption{Pentacene: Pentacene is a \acs{PAH} consisting of five linearly fused benzene rings. It is used in electronic devices such as thin-film transistors, organic photovoltaic cells and organic light-emitting diodes.
        }
        \label{fig:cti_molecules}
    \end{subfigure}%
    \hfill
    \begin{subfigure}[t]{0.3\textwidth}
        \centering
        \includegraphics[width=\textwidth]{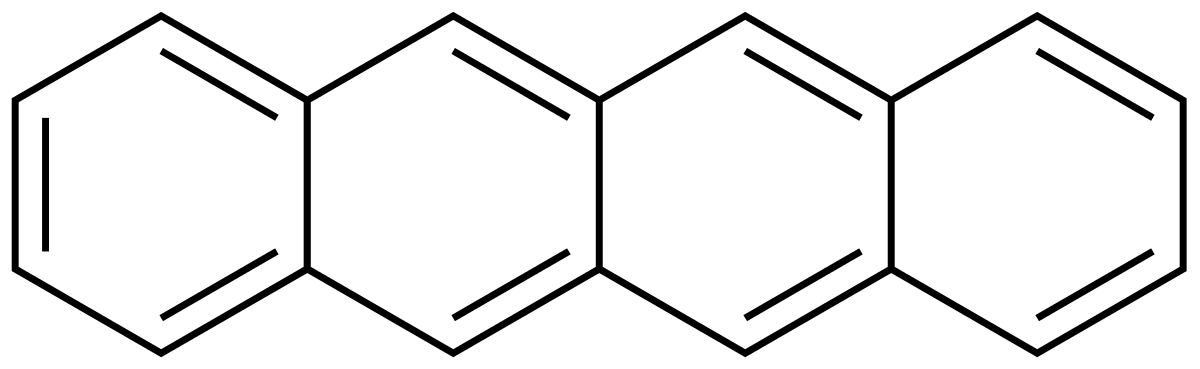}
        \caption{Tetracene: Tetracene is a \acs{PAH} consisting of four linearly fused benzene rings. Its charge mobility is lower than that of pentacene, but it has better stability under ambient conditions.
        } 
        \label{fig:image2}
    \end{subfigure}
    \hfill
    \begin{subfigure}[t]{0.3\textwidth}
        \centering
        \includegraphics[width=\textwidth]{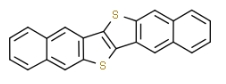}
        \caption{\acs{DNTT}: \acf{DNTT} is a heterocyclic compound containing fused thiophene and naphthalene rings. It has been utilized as a p-type semiconductor material in organic thin-film transistors and organic photovoltaics. Its molecular structure makes it a good candidate for use in electronic devices due to its high hole mobility.
        }
        \label{fig:image3}
    \end{subfigure}
    \caption{Chemical structures of organic semiconductors composed primarily of carbon and hydrogen atoms arranged in polycyclic aromatic hydrocarbon rings.
}
    \label{fig: mol_struct_DNTT}
\end{figure}

To test \ac{DAIMON}, we chose to apply the pipeline in an unsupervised manner using a simple \ac{GNN} as a backbone. Specifically, the source domain contains pentacene and tetracene, \acp{PAH} made of linearly fused benzene rings. The target domain is \ac{DNTT}, a molecule that, in addition to carbon and hydrogen, also contains sulfur and has a far more diverse cyclic structure. The molecules are shown in \cref{fig:cti_molecules}.

We compare the results with the baseline \ac{GNN}. As can be seen in \cref{fig:charge_transfer_integral_results}, the results are better by almost an order of magnitude. More importantly, they come as a result of label-agnostic training for the source domain. Since simulating the \ac{CTI} for a sufficiently large database is the time bottleneck of the entire process, this generalizing unsupervised pipeline is an important step for material prediction.

\FloatBarrier
As can be seen, \ac{DAIMON} performs an order of magnitude better than the baseline \ac{GNN}. Critically, it managed to predict the interaction of molecules with elements and structures not present in the dataset. This is a strong indication that our method is pushing the backbone \ac{GNN} towards invariant representations, and consequently to a more physical understanding of the task.

\subsection{Energies and Forces Prediction}\label{subseq:fidelity}
For the second case, we demonstrate the strength of our model on a far more widely studied application.
Molecular energy and force predictions have significant implications for material simulation and design. To this end, substantial effort has been dedicated to developing foundational models capable of giving accurate predictions. These models can then be incorporated into simulations to expedite relaxation processes. These models, however, do not explicitly train for transferability, instead relying heavily on large and diverse datasets to achieve it. This is a sufficient approach for established materials, where millions of calculations have already been made. In novel or computationally expensive materials, however, where extensive datasets do not exist, the sheer complexity of foundational models works against them as they achieve limited performance on labeled data and often fail on unlabeled ones. 
Given the increased complexity of this problem, we chose to demonstrate the efficacy of \ac{DAIMON} by adapting a widely used foundational model, MACE, and testing it on a benchmark dataset, the \ac{rMD17} \cite{md17}. We predict the energies and forces of both seen and unseen molecules and compare them with a baseline MACE trained from scratch. As is common, we predict the energy difference of every configuration to its lowest energy state.  Forces are predicted as the gradient of the energy with respect to the coordinates of each atom. Therefore, the energy pre-processing should not affect the force accuracy.

    
    

\begin{figure}[htbp]
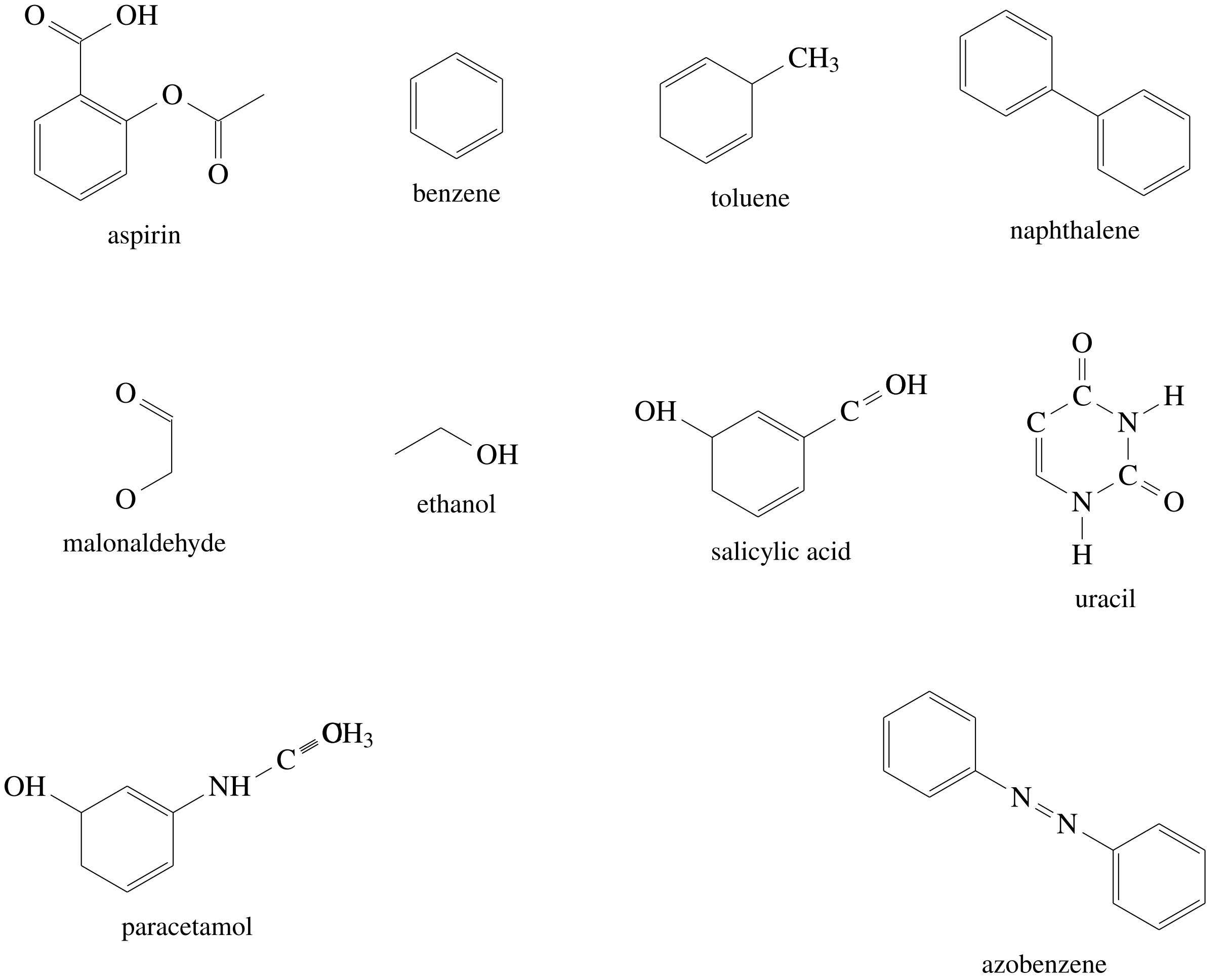

    \centering
    \setchemfig{atom sep=1.8em}
    \setlength{\tabcolsep}{8pt}


    \begin{minipage}[c]{0.23\textwidth}
        \centering
        \chemfig{
            *6(-=-(
                -O-[::-60](=[::-60]O)-[::+60]
            )=(
                -(=[::+60]O)-[::-60]OH
            )-=-)
        }

        \vspace{8pt}
        {\small aspirin}
    \end{minipage}
    \hfill
    \begin{minipage}[c]{0.20\textwidth}
        \centering
        \chemfig{*6(-=-=-=)}

        \vspace{8pt}
        {\small benzene}
    \end{minipage}
    \hfill
    \begin{minipage}[c]{0.20\textwidth}
        \centering
        \chemfig{*6(-=-(-CH_3)-=-)}

        \vspace{8pt}
        {\small toluene}
    \end{minipage}
    \hfill
    \begin{minipage}[c]{0.25\textwidth}
        \centering
        \chemfig{*6(-=-=-(-*6(-=-=-=))=)}

        \vspace{8pt}
        {\small naphthalene}
    \end{minipage}

    \par\vspace{30pt}


    \begin{minipage}[c]{0.23\textwidth}
        \centering
        \chemfig{
            O=[:-30](-[::-60]-[::-60]O)
        }

        \vspace{8pt}
        {\small malonaldehyde}
    \end{minipage}
    \hfill
    \begin{minipage}[c]{0.20\textwidth}
        \centering
        \chemfig{-[:30]-[::-60]OH}

        \vspace{8pt}
        {\small ethanol}
    \end{minipage}
    \hfill
    \begin{minipage}[c]{0.25\textwidth}
        \centering
        \chemfig{
            *6(-=-(-C(=O)OH)=-(-OH)-)
        }

        \vspace{8pt}
        {\small salicylic acid}
    \end{minipage}
    \hfill
    \begin{minipage}[c]{0.20\textwidth}
        \centering
        \chemfig{
            *6(-N(-H)-C(=O)-N(-H)-C(=O)-C=)
        }

        \vspace{8pt}
        {\small uracil}
    \end{minipage}

    \par\vspace{30pt}


    \begin{minipage}[c]{0.30\textwidth}
        \centering
        \chemfig{
            *6(-=-(-NH-C(=O)-CH_3)=-(-OH)-)
        }

        \vspace{8pt}
        {\small paracetamol}
    \end{minipage}
    \hfill
    \begin{minipage}[c]{0.30\textwidth}
        \centering
        \chemfig{
            *6(-=-=-(-N=N-*6(-=-=-=))=)
        }

        \vspace{8pt}
        {\small azobenzene}
    \end{minipage}

    \caption{
       Molecular structures of the \acs{rMD17} dataset
    }
    \label{fig:md17_molecules}

\end{figure}

\begin{figure}[h!]
    \centering

    \begin{subfigure}{\linewidth}
        \centering
        \includegraphics[width=\linewidth]{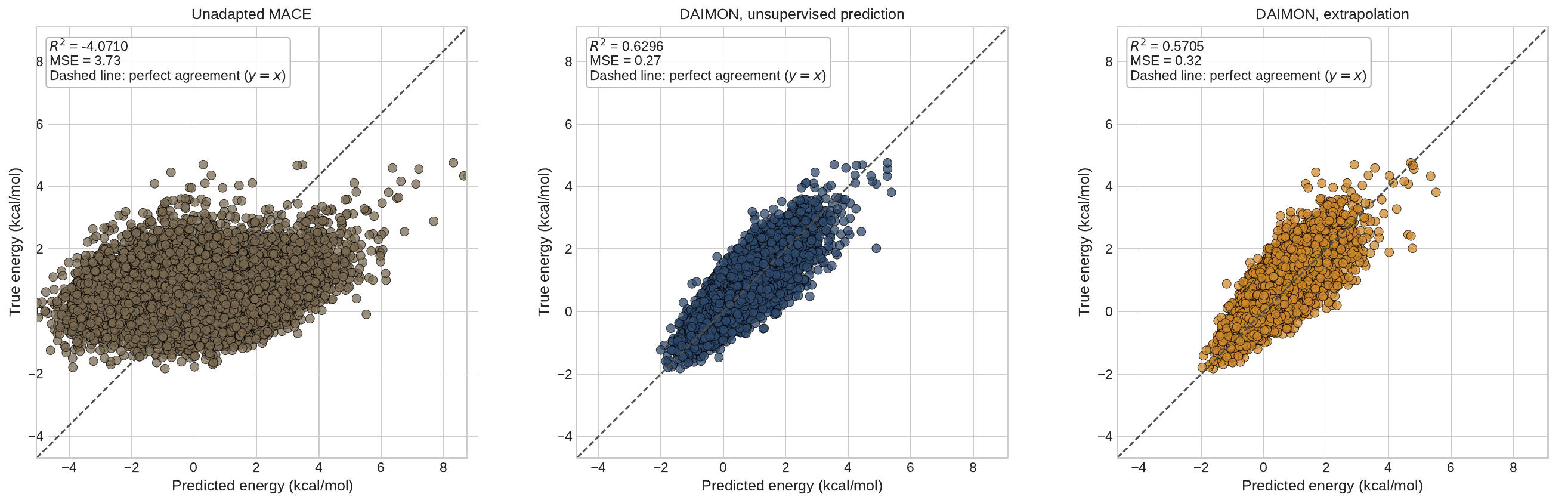}
        \caption{Energy comparison for the out-of-domain molecule salicylic acid.}
        \label{fig:md17_comp_energies}
    \end{subfigure}

    \vspace{0.5cm}

    \begin{subfigure}{\linewidth}
        \centering
        \includegraphics[width=\linewidth]{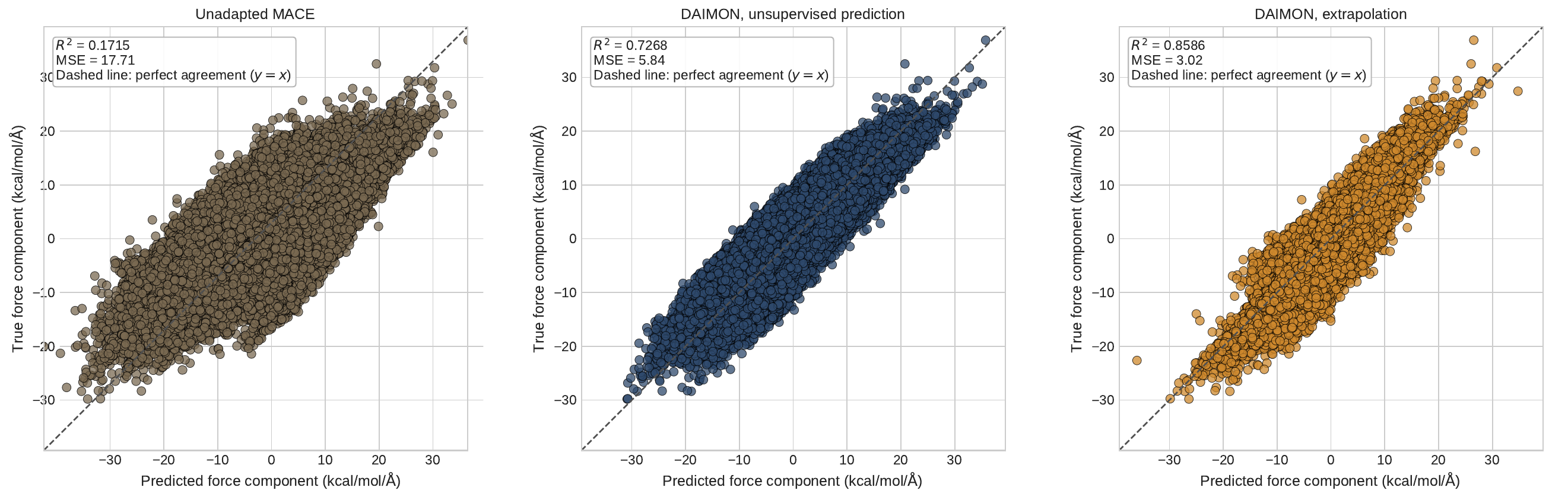}
        \caption{Force comparison for the out-of-domain molecule salicylic acid.}
        \label{fig:md17_comp_forces}
    \end{subfigure}

    \caption{Predictions of energies and forces,  from left to right, Unadapted MACE, DAIMON with molecule structure present but no corresponding label during training, DAIMON with neither molecule structure nor label present during training.}
    \label{fig:md17_comparison}
\end{figure}

MACE is a model with multiple interaction layers. Applying \ac{DA} only on the last layer is unreasonably restrictive, as the initial layers have already incorporated fairly strong domain-specific information. To this end, we apply the \ac{DA} loss on every interaction layer on a per atom basis, with progressively higher weights the closer the layer is to the output. In this way, we make sure that each atom is evaluated based on its surroundings rather than its source, and the model progressively strips all the domain specific features. Further, upon investigation, it was found that, initially, the domain discriminator and the energy and force predictors were in conflict, as the model was not yet sufficiently trained to sustain two simultaneous complex objectives. In addition, the energy and force objectives were most easily fulfilled by overfitting on the source domain, which contradicts the discriminator objective. Therefore, we applied a sinusoidal learning rate with a phase difference of $\pi /2 $. In this way, we alternated the model training between primarily task focused and primarily discriminator focused to ensure that each branch has sufficient time to learn before switching to the other. The energy and force predictions for salicylic acid are shown in \cref{fig:md17_comp_energies} and \cref{fig:md17_comp_forces}.

The full analysis of the energy predictions, in terms of $R^2$ and \ac{MAE}, can be seen in \cref{tab:energies_comparison}.


\begin{table}[htp]
\caption{Comparison of the performance of unadapted MACE and \acs{DAIMON} with a MACE backbone on the prediction of energies} \label{tab:energies_comparison}
\centering
\begin{tabular}{@{}cccccll@{}}
\toprule
                                   & \multicolumn{2}{c}{Baseline}                          & \multicolumn{2}{c}{\acs{DAIMON}}                          & \multicolumn{2}{c}{$\%$ Improvement}                \\
                                   & $R^2$                      & \acs{MAE} (kcal/mol)           & $R^2$                    & \acs{MAE} (kcal/mol)           & \multicolumn{1}{c}{$R^2$} & \multicolumn{1}{c}{\acs{MAE}} \\
\multicolumn{7}{c}{Source Molecules} \\
Azobenzene & 0.88 & 0.32 & 0.98 & 0.11 & 11.44 & 176.90 \\
Benzene & 0.89 & 0.12 & 0.97 & 0.07 & 8.60 & 75.79 \\
Ethanol & 0.98 & 0.07 & 0.98 & 0.08 & 0.29 & -3.10 \\
Malonaldehyde & 0.88 & 0.19 & 0.98 & 0.07 & 11.13 & 152.67 \\
Uracil & 0.95 & 0.13 & 0.98 & 0.09 & 2.54 & 47.57 \\
\\ \midrule
\multicolumn{7}{c}{Target Molecules} \\
Aspirin & -0.40 & 0.90 & 0.40 & 0.59 & 199.38 & 53.51 \\
Naphthalene & -3.75 & 1.89 & 0.88 & 0.25 & 123.43 & 671.41 \\
Paracetamol & -0.70 & 1.08 & 0.68 & 0.43 & 196.35 & 150.32 \\
Salicylic Acid & -4.07 & 1.63 & 0.63 & 0.41 & 115.46 & 293.61 \\
Toluene & -10.41 & 2.69 & 0.91 & 0.19 & 108.70 & 1284.59 \\
\bottomrule
\end{tabular}
\end{table}

\FloatBarrier

The force predictions, arguably the most important aspect, are shown in \cref{tab:force_comparison}.

\begin{table}[htp]
\caption{Comparison of the performance of unadapted MACE and \acs{DAIMON} with a MACE backbone on the prediction of forces}\label{tab:force_comparison}
\centering

\begin{tabular}{@{}cccccll@{}}
\toprule
                                   & \multicolumn{2}{c}{Baseline}                          & \multicolumn{2}{c}{\acs{DAIMON}}                          & \multicolumn{2}{c}{$\%$ Improvement}                \\
                                   & $R^2$                      & \acs{MAE}  (kcal/mol/Å)         & $R^2$                    & \acs{MAE} (kcal/mol/Å)           & \multicolumn{1}{c}{$R^2$} & \multicolumn{1}{c}{\acs{MAE}} \\
\multicolumn{7}{c}{Source Molecules} \\
Azobenzene & 0.99 & 0.33 & 1.00 & 0.19 & 0.70 & 75.89 \\
Benzene & 1.00 & 0.16 & 1.00 & 0.06 & 0.32 & 154.93 \\
Ethanol & 0.98 & 0.39 & 0.99 & 0.24 & 1.17 & 63.05 \\
Malonaldehyde & 0.98 & 0.47 & 0.99 & 0.34 & 0.97 & 36.78 \\
Uracil & 0.99 & 0.40 & 0.99 & 0.33 & 0.42 & 20.39 \\
\\ \midrule
\multicolumn{7}{c}{Target Molecules} \\
Aspirin & 0.16 & 2.40 & 0.78 & 1.35 & 392.38 & 77.65 \\
Naphthalene & 0.93 & 0.85 & 0.90 & 0.90 & -3.19 & -4.84 \\
Paracetamol & 0.50 & 1.93 & 0.76 & 1.38 & 51.39 & 39.53 \\
Salicylic Acid & 0.17 & 2.70 & 0.73 & 1.50 & 323.70 & 80.45 \\
Toluene & 0.78 & 1.07 & 0.94 & 0.49 & 21.26 & 117.99 \\
\bottomrule
\end{tabular}
\end{table}

As can be seen, unadapted MACE fails significantly on most target energies and forces. In contrast, \ac{DAIMON} has a marked increase in accuracy in the target domain. Additionally, we can observe a small improvement in the source domain. The results above are significant as they pave the way for models that can be deployed on novel, hard-to-simulate material families and generalize to them from a highly sparse dataset. \ac{DAIMON} can then serve as a machine-learned force field or energy prediction model, thus speeding up material investigation.
Further, it must be noted that DAIMON adds no additional computational cost during deployment, as the discriminator branch, the only addition to MACE, is unused outside training, leaving the model identical to the unadapted MACE, albeit trained with increased generalization potential.

\section{Methods}
\begin{figure}[h!]
    \centering
    \includegraphics[width=\linewidth]{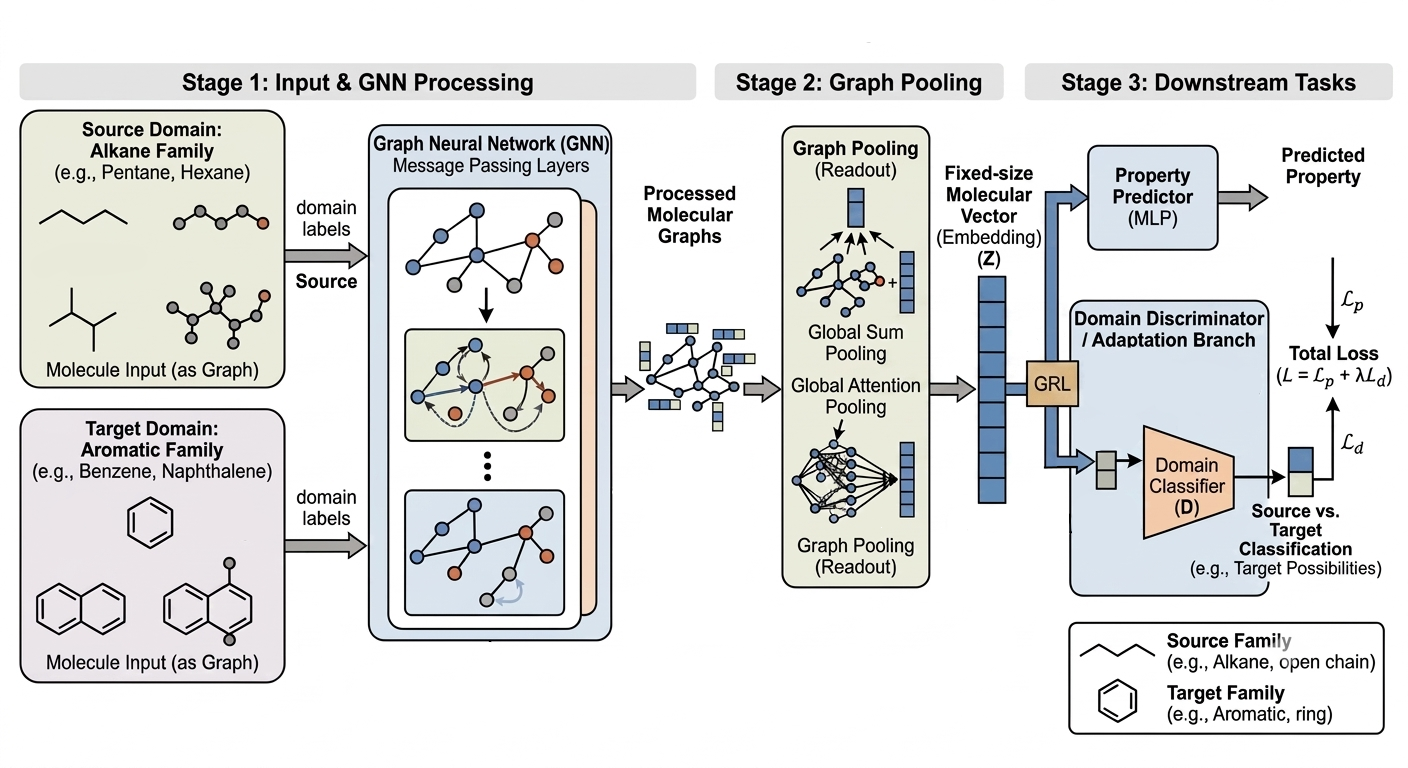}
    \caption{General \acs{DAIMON} pipeline. The graph representation is processed through a \acs{GNN} and the resulting embedding vector is used to predict both the task and the domain the molecule came from. A gradient reversal layer between the domain discriminator and the embedding vector ensures that the optimization process focuses on extracting as much task information as possible and stripping as much domain-specific information as possible, thus achieving an accurate and general model. It must be noted that this pipeline can also work in a semi-supervised way, where some domains have no task labels, instead being directed only through the discriminator branch for increased generalization with a fraction of the labeling necessity.}
    \label{fig:pipeline}
\end{figure}

The general pipeline consists of a \ac{GNN}, a type of deep model well suited for extracting molecular properties. By construction, even unmodified, such models are rotation and translation invariant and can condense a molecule of arbitrary size into a fixed-size representation. This representation vector is used as input into two distinct models, one designed to predict the molecular property of interest (the predictor) and the other to identify from which molecule family the input came (the discriminator). The discriminator is responsible for stripping the graph output of any information specific to one molecule rather than general. To this end, and to avoid an undertrained discriminator, we reverse the gradient of the discriminator loss at the graph output level. The general pipeline can be seen in \cref{fig:pipeline}.

\FloatBarrier
\subsection{Graph Neural Networks}

\Acp{GNN}, introduced in the 1990s and 2000s, are a type of \ac{NN} designed to process graph-structured data~\cite{4700287,doi:10.1021/ci940128y,572108,1555942}. A graph is a mathematical representation of data, consisting of nodes (e.g., entities like people or atoms) connected by edges (e.g., relationships like friendships or bonds). All three graph attributes---nodes, edges, and the graph itself---can store information. \Acp{GNN} aim to solve problems by using graph-structured data as input.


\Acp{GNN} often require permutation invariance and, depending on the labeling task, rotation and translation invariance or equivariance~\cite{gasteiger2020directional}. As nodes, edges, and the graph can store information, \acp{GNN} often embed feature vectors for all three graph attributes. Compared to classical \acp{NN}, the input size for each sample can vary and is not fixed. Different training samples often have varying numbers of nodes and edges. Problems being solved with \acp{GNN} can be separated into node-, edge-, or graph-level tasks, i.e., problems where the \ac{GNN} has to predict properties of either nodes, edges, or the entire graph \cite{sanchez-lengeling2021a}. They typically employ \textbf{message passing} and \textbf{pooling} techniques for these predictions.

\subsection{Message Passing in GNNs}
\Acp{MPNN} are \acp{GNN} where the feature vectors of the graph attributes---nodes, edges, and the graph itself---are updated based not only on their previous feature vectors but also on a message. Formally, the update for a node feature vector $x_v^{k+1}$ is given by 
\begin{equation}
x_v^{k+1} = U_k\left(x_v^k, m_v^{k+1}\right),
\end{equation}
where $U_k$ is the update function and $m_v^{k+1}$ is the message. The update function $U_k$, typically a \ac{MLP}, is a learnable, differentiable function. The message may depend on the feature vectors of the node itself $x_v$, neighboring nodes $x_u$, the edges between them $e_{vu}$, and the graph $g$. A message is given by
\begin{equation}\label{eq:message}
m_v^{k+1} = \bigoplus_{u \in N(v)} M_k\left(x_v^k, x_u^k, e_{vu}^k, g^k\right),
\end{equation}
where $\bigoplus_{u \in N(v)}$ denotes an aggregation function over all direct neighbors of node $v$, $M_k$ is the message function, and $x_u$ is a neighboring node. For the aggregation function $\bigoplus_{u \in N(v)}$, common choices include the sum $\sum_{u \in N(v)}$, the mean $\frac{1}{N(v)} \sum_{u \in N(v)}$, or the maximum $\max_{u \in N(v)}$, as these functions ensure rotation, translation, and permutation invariance~\cite{sanchez-lengeling2021a}. The message function $M_k$ is often an \ac{MLP}~\cite{gilmer2017neuralmessagepassingquantum}.

Since its introduction in 2017, the concept of message passing has evolved~\cite{gilmer2017neuralmessagepassingquantum}. Techniques have been proposed that incorporate elements beyond graph attributes---nodes, edges, and the graph---in the message~\cite{gasteiger2020directional}. Message passing has also expanded from direct neighbors to elements at arbitrary distances~\cite{gasteiger2022diffusionimprovesgraphlearning,battaglia2018relationalinductivebiasesdeep}. Additionally, the concept can be extended from undirected to directed graphs~\cite{gilmer2017neuralmessagepassingquantum}.

Significant research has focused on optimizing update functions. Various architectures have been proposed, including Graph Convolutional Networks (GCNs)~\cite{kipf2017semisupervisedclassificationgraphconvolutional}, Graph Attention Networks (GATs)~\cite{velickovic2018graph}, Graph Diffusion Convolution (GDC)~\cite{gasteiger2022diffusionimprovesgraphlearning}, and Graph Nets~\cite{battaglia2018relationalinductivebiasesdeep}.

\subsection{Pooling in GNNs}
Pooling techniques are used to compute the graph feature vector $g$ or to update it via message passing. These aggregate information from all nodes and edges of a graph. The graph feature vector can be updated via message passing with the functions

\begin{equation} \label{eq:pooling}
\begin{aligned}
    m_g^{k+1} &
    = \bigoplus_{v,u \in G} M_k(x_v^k, e_{vu}^k), \\
    g^{k+1} &= U_k\left(g^k, m_g^{k+1}\right)
\end{aligned}
\end{equation}
where $\bigoplus_{v,u \in G}$ denotes an aggregation function over all nodes $x_v$ and edges $e_{vu}$ of graph $G$. For the aggregation function $\bigoplus_{v,u \in G}$, the operations sum, mean, or max are typically chosen. The message function $M_k$ and update function $U_k$ are usually learnable \acp{MLP}. Often, no graph feature vector $g$ is embedded, and it is only computed via pooling. Additionally, often only node feature vectors $x_v$ are aggregated.

\subsection{Equivariant Message Passing and MACE}
For atomistic systems, graphs are typically constructed by treating atoms as nodes and connecting all atom pairs within a cutoff radius $r_c$. The edge vector $\vec{r}_{vu} = \vec{r}_u - \vec{r}_v$ then carries the geometric information. The target is usually the potential energy $E$ of the system, which is invariant under rotations, translations, and reflections, while the forces $\vec{F}_v$ are equivariant to them. Instead of enforcing this symmetry through data augmentation, equivariant \acp{GNN} build it into the architecture by expressing node features as irreducible representations of $\mathrm{O}(3)$, each characterized by a degree $l$ and an order $m \in \{-l, \dots, l\}$ \cite{gasteiger2020directional}. 

MACE (Multi-Atomic Cluster Expansion) is an equivariant \ac{MPNN} that combines this concept with the \ac{ACE} formalism \cite{batatia2022mace}. In contrast to the pairwise messages in \cref{eq:message}, MACE computes messages that contain many-body information within a single layer, which reduces the number of required message passing iterations. Each layer consists of three steps. First, the neighboring node features are projected onto a one-particle basis,
\begin{equation}
A_v^{k} = \sum_{u \in N(v)} R_k\left(\lVert \vec{r}_{vu} \rVert\right) \, Y\left(\hat{r}_{vu}\right) \, W_k x_u^k,
\end{equation}
where $R_k$ is a learnable radial function (an \ac{MLP} acting on a radial basis), $Y$ are the spherical harmonics of the unit vector $\hat{r}_{vu}$, and $W_k$ is a learnable linear mixing of the features. Second, the one-particle basis is combined into higher-order features via repeated tensor products, contracted with Clebsch-Gordan coefficients $C$ to maintain equivariance,
\begin{equation}
B_v^{k,\nu} = C^{\nu} \left( A_v^{k} \otimes \dots \otimes A_v^{k} \right) \quad (\nu \text{ times}).
\end{equation}
Third, the message is a learnable linear combination of these features up to a chosen correlation order $\nu_{max}$, and the node is updated as
\begin{equation}
\begin{aligned}
    m_v^{k+1} &= \sum_{\nu=1}^{\nu_{max}} W_{\nu}^{k} \, B_v^{k,\nu}, \\
    x_v^{k+1} &= U_k\left(x_v^k, m_v^{k+1}\right) = W_k' \, m_v^{k+1} + W_k'' \, x_v^k,
\end{aligned}
\end{equation}
where the update function $U_k$ is a linear function with a skip connection. A message containing correlation order $\nu$ describes the interaction of $\nu + 1$ atoms, i.e., a body order of $\nu + 1$.

The site energy $E_v$ is computed by a readout function applied to the node features of all layers, and the total energy is obtained via sum pooling,
\begin{equation}
E = \sum_{v \in G} E_v = \sum_{v \in G} \sum_{k} \mathrm{Readout}_k\left(x_v^k\right).
\end{equation}
Analogous to \cref{eq:pooling}, this is an aggregation over all nodes of the graph. The forces follow from automatic differentiation, $\vec{F}_v = -\nabla_{\vec{r}_v} E$, which guarantees that they are energy-conserving. Typically, two message passing layers are sufficient, since the many-body messages already provide a large effective receptive field \cite{batatia2022mace}.

\subsection{Domain Adaptation}
\Ac{DA} is an \ac{ML} technique in the category of transfer learning. It addresses the challenge of a distribution shift between training (source domain) and testing datasets (target domain). The two distributions are different but related \cite{5288526}. Importantly, labeled samples are available in the source domain. Here, we only consider unsupervised \ac{DA}, where no labels for the target domain exist. This technique aids in scenarios where labeled data in the target domain is scarce. Additionally, it addresses problems where models are unable to generalize to closely related, unlabeled domains. Classical \acp{NN}, like \acp{GNN}, perform poorly in this regard.

Formally, assume an input space \(\mathcal{X}\) and an output space \(\mathcal{Y}\). The \textit{source domain} \(\mathcal{S}_d = \{(\mathbf{x}_s, y_s)\}\) consists of samples \(\mathbf{x}_s \in \mathcal{X}\) and task labels \(y_s \in \mathcal{Y}\) (for classification or regression), drawn from a distribution \(P_s(\mathbf{x}_s, y_s)\). The \textit{target domain} \(\mathcal{T}_d = \{(\mathbf{x}_t, y_t)\}\) consists of samples \(\mathbf{x}_t \in \mathcal{X}\) and unobserved task labels \(y_t \in \mathcal{Y}\), drawn from a distribution \(P_t(\mathbf{x}_t, y_t)\), where \(P_s \neq P_t\). In \ac{DA}, no labeled target samples \(y_t\) are available during training. The objective is to learn a mapping \(f_t: \mathcal{X} \to \mathcal{Y}\) such that \(f_t(\mathbf{x}_t) \approx y_t\) by using the labeled source data.

Many methods try to achieve this by matching the feature distributions of the source and target domains. One popular way to match the feature distributions with a learnable function is \textit{Unsupervised Domain Adaptation by Backpropagation}~\cite{ganin2015unsuperviseddomainadaptationbackpropagation}.

Here instead of finding an analytical function that aligns both distributions we use a learnable function by backpropagation. Additionally, the learning process is integrated into one architecture that learns allining feature distribution and predicting labels at the same time.

\subsection{Unsupervised Domain Adaptation by Backpropagation}
Introduced in 2015, \textit{Unsupervised Domain Adaptation by Backpropagation}~\cite{ganin2015unsuperviseddomainadaptationbackpropagation}, also known as \acp{DANN}~\cite{ganin2016domainadversarialtrainingneuralnetworks}, makes use of the \textit{covariate shift} assumption~\cite{SHIMODAIRA2000227}. Formally, in this assumption, $X$ represents the covariates and $Y$ the labels. A covariate shift occurs when $P_{\text{train}}(X) \neq P_{\text{test}}(X)$, but $P_{\text{train}}(Y \mid X) = P_{\text{test}}(Y \mid X)$. The assumption posits that if one aligns $P_{\text{train}}(X) = P_{\text{test}}(X)$, one achieves the same prediction accuracy on training and test domains. Relying on the covariate shift assumption, \ac{DANN} employs two techniques:
\begin{enumerate}
    \item Finding a function $f_s$ that maps source domain inputs to their labels, $f_s(x_s) \approx y_s$, for the labeled source domain $\mathcal{S}_d = \{(\mathbf{x}_s, y_s)\}$.
    \item Aligning the feature distributions of the source $P_s(\mathbf{x}_s)$ and unlabeled target domain $P_t(\mathbf{x}_t)$ to be domain-invariant.
\end{enumerate}
By achieving both, the method assumes the source function $f_s$ generalizes to predict the labels of target domain inputs, $f_t(x_t) \approx y_t$, with $f_t = f_s$, for the unlabeled target domain $\mathcal{T}_d = \{(\mathbf{x}_t, y_t)\}$.

In the following part of this section, we will explain how \ac{DANN} accomplishes both techniques in one \ac{NN} architecture trained via backpropagation. The concept adds a second label dimension to each sample. In addition to the task label, we add a domain label to each sample according to:
\begin{equation}
\begin{aligned}
    d_i = 0 & \quad \text{if} & \mathbf{x}_i \sim \mathcal{S}_d(\mathbf{x}), \\ 
    d_i = 1 & \quad \text{if} & \mathbf{x}_i \sim \mathcal{T}_d(\mathbf{x}).
\end{aligned}
\end{equation}
Now we have source domain $\mathcal{S}_d = \{(\mathbf{x}_s, y_s, d_s)\}$ and target domain $\mathcal{T}_d = \{(\mathbf{x}_t, y_t, d_t)\}$ samples, with target domain task labels being unavailable during training.


The concept starts by defining a deep \ac{NN} architecture that learns a function mapping every input sample $\mathbf{x}$ to its task label $y \in \mathcal{Y}$ and its domain label $d \in \{0,1\}$, with task label prediction loss $L_y$ and domain label classification loss $L_d$. This \ac{NN} can be split into three parts. First, a \textit{feature extractor} network $G_f$ learns a mapping from the inputs $\mathbf{x}$ to a feature vector $\mathbf{f}$, i.e., $\mathbf{f} = G_f(\mathbf{x}, \theta_f)$. Second, a \textit{task label predictor} learns a mapping from its input, the feature vector $\mathbf{f}$, to the task labels $y$, i.e., $y = G_y(\mathbf{f}, \theta_y)$. Third, a \textit{domain label classifier} learns a mapping from its input, also the same feature vector $\mathbf{f}$, to the domain classification $d \in \{0,1\}$, i.e., $d = G_d(\mathbf{f}, \theta_d)$. All three networks can include several feed-forward layers.

During training, we want to minimize the task label prediction loss $L_y$ in order to get accurate predictions of observed task labels in the source domain. This ensures that the parameters of networks $G_f$ and $G_y$ are capable of predicting the source domain task label $y$. Additionally, the feature vector $\mathbf{f}$ will contain relevant features.

On the domain label front, we want $G_f(\mathbf{x}, \theta_f)$ to output a feature vector $\mathbf{f}$ that is maximally domain-invariant, therefore maximizing the domain label classification loss $L_d$ in $G_f$. At the same time, we want $G_d(\mathbf{f}, \theta_d)$ to predict the invariance of the feature vectors $\mathbf{f}$ well, therefore minimizing the domain label classification loss $L_d$ in $G_d$. Formally, this leads us to the error function
\begin{equation}
\begin{aligned}
E(\theta_f, \theta_y, \theta_d) &= \sum_{i=1,\ldots,N}^{d_i=0} L_y \left( G_y \left( G_f (\mathbf{x}_i; \theta_f); \theta_y \right), \mathbf{y}_i \right)
- \lambda \sum_{i=1,\ldots,N} L_d \left( G_d \left( G_f (\mathbf{x}_i; \theta_f); \theta_d \right), d_i \right) \\
&= \sum_{i=1,\ldots,N}^{d_i=0} L_y^i (\theta_f, \theta_y) - \lambda \sum_{i=1,\ldots,N} L_d^i (\theta_f, \theta_d),
\end{aligned}
\end{equation}
where $\lambda$ denotes a hyperparameter that can be used to balance the two losses. 
For the learnable parameters $\theta_f$, $\theta_y$, $\theta_d$, one can formally write down the goal that leads to a saddle point
\begin{equation}
\begin{aligned}
(\hat{\theta}_f, \hat{\theta}_y) &= \arg \min_{\theta_f, \theta_y} E(\theta_f, \theta_y, \hat{\theta}_d), \\
\hat{\theta}_d &= \arg \max_{\theta_d} E(\hat{\theta}_f, \hat{\theta}_y, \theta_d).
\end{aligned}  
\end{equation}

\subsection{Gradient Reversal Layer}
In order to find this saddle point in this min-max objective, one has to adapt the backpropagation rules. Formally, the required parameter update rules can be written down as
\begin{equation}
\begin{aligned}
\theta_f &\leftarrow \theta_f - \mu \left( \frac{\partial L_y}{\partial \theta_f} - \lambda \frac{\partial L_d}{\partial \theta_f} \right), \\
\theta_y &\leftarrow \theta_y - \mu \frac{\partial L_y}{\partial \theta_y}, \\
\theta_d &\leftarrow \theta_d - \mu \frac{\partial L_d}{\partial \theta_d}.
\end{aligned}
\label{eq:dann_updates}
\end{equation}
where $\mu$ denotes the learning rate and $\lambda$ is a constant that can be used to balance the trade-off between the objectives. One can see that the change coming from the gradient of the domain label loss $L_d$ with respect to the learnable parameter $\frac{\partial L_d}{\partial \theta_d}$ is different from that for the feature extractor and domain classifier parameters. For the feature extractor network, it is multiplied by $-\lambda$. This change is not possible with classical \ac{SGD}. In order to make it possible, a \ac{GRL} is introduced. It is located between the feature extractor $G_f$ and domain classifier $G_d$ networks. Formally, the \ac{GRL} can be written as two functions

\begin{equation}
\begin{aligned}
    &\text{GRL}_\lambda (\mathbf{x}) &&= \mathbf{x}, \\
    &\frac{\partial \text{GRL}_\lambda (\mathbf{x})}{\partial \mathbf{x}} &&= -\lambda \mathbf{I}
\end{aligned}
\end{equation}
where the derivative does not match the original function. For a feature extractor parameter $\theta_f$, the \ac{GRL} first multiplies the partial derivative of the domain label classification loss $L_d$ with respect to the feature vector $\mathbf{f}$ by $-\lambda$. This partial derivative is then multiplied by the remaining partial derivative with respect to the parameter $\theta_f$. Formally, the process can be expressed as
\begin{equation}
    \begin{aligned}
        1.\quad &-\lambda \frac{\partial L_d}{\partial d} \frac{\partial d}{\partial f} &&= -\lambda \frac{\partial L_d}{\partial f}, \\
        2.\quad &-\lambda \frac{\partial L_d}{\partial d} \frac{\partial d}{\partial f} \frac{\partial f}{\partial \theta_f} &&= -\lambda \frac{\partial L_d}{\partial f} \frac{\partial f}{\partial \theta_f} = -\lambda \frac{\partial L_d}{\partial \theta_f}.
    \end{aligned}
\end{equation}
With the help of the \ac{GRL}, the error function can be formally updated to
\begin{equation}
\begin{aligned}
\tilde{E}(\theta_f, \theta_y, \theta_d) &= \sum_{\substack{i=1,\ldots,N \\ d_i=0}} L_y \left( G_y \left( G_f \left( \mathbf{x}_i; \theta_f \right); \theta_y \right), y_i \right) \\
&\quad + \sum_{i=1,\ldots,N} L_d \left( G_d \left( \text{GRL}_\lambda \left( G_f \left( \mathbf{x}_i; \theta_f \right) \right); \theta_d \right), d_i \right),
\end{aligned}
\end{equation}
with an \ac{SGD} update for $\mathbf{\theta} = (\theta_f, \theta_y, \theta_d)^T$ now being
\begin{equation}
    \mathbf{\theta} \leftarrow \mathbf{\theta} - \mu \frac{\partial \tilde{E}(\mathbf{\theta})}{\partial \mathbf{\theta}},
    \label{eq:update_rule}
\end{equation}
which is equivalent to the update rules in Equation \eqref{eq:dann_updates}. During training, the feature vector becomes domain-invariant, and the task label prediction network is able to predict labels for the target domain. If target domain labels are available, they can easily be trained on by passing them through the task label prediction network $G_y$. After training, the domain label classification network $G_d$ can be removed, and a classical \ac{NN} is obtained for inference.

\section{Discussion}
In this work , we have presented DAIMON,  a concrete methodology based on domain adversarial training to enable molecular property predictions of unlabeled samples. We deploy our pipeline on two highly diverse cases, using different backbone predictors to showcase both the versatility and high value of our framework. The first case is the prediction of the Charge Transfer Integral using a domain adapted GNN and comparing it with predictions from a non adapted one. The molecule used for the out of domain prediction notably contained an element as well as a ring topology absent from the dataset. In this case, DAIMON, performed approximately 20 times better than its unadapted counterpart. The second case was more complex, namely the energy and force prediction of the md17 dataset (revised). Given the complexity of the task, we used MACE as a backbone predictor, adapted with DAIMON.  Given this dataset's diversity, we were also able to test DAIMON on unlabeled but present in the training, as well as fully unused for training molecules. For every unlabeled molecule DAIMON significantly outperformed the baseline by a factor of 1.5 to 14, with the fully concealed molecule exhibiting approximately a 10 fold improvement. 
Compared with the existing strategies for transferability  DAIMON occupies a distinct niche. 
Large datasets required for a relatively general model are scarce, while labeled data for fine tuning and adaptation are scarce, especially in novel material applications, where machine learning is most useful.
Active learning and Bayesian optimization mitigate this cost but never fully reduce it. Further, those strategies rely on a continuous label acquisition loop, while DAIMON relies on training time  adaptation. Additionally, they can also be seamlessly incorporated in DAIMON so that the model is further refined with targeted data acquisition. 
This generalization benefit does not affect deployment resources, as the discriminator branch is discarded, leaving a backbone identical to the baseline, but with extrapolative abilities. 
 Further, because the approach only adds a discriminator branch and a gradient reversal layer to the backbone's latent representation, it is agnostic to the architecture and can be combined with future foundational models or simple GNNs as the case might require.
DAIMON, however, exhibits some limitations that need to be accounted for when deploying it. 
The discriminator loss and relevant architecture contribute to the stiffness of the optimization problem reducing the potential accuracy as compared to a fully labeled training. Further, especially in  the initial training phase, the discriminator and the predictor loss are in competition, necessitating tailored training strategies to mitigate. 
Despite these limitations, DAIMON can demonstrably bridge the chemistry and physics gap between labeled, large datasets and small unlabeled novel material applications, thus enabling artificial intelligence to be deployed at the forefront of material research.


\section{Code Availability}
Code will be made available upon publication via git.
\section{Data Availability}
Data will be made available upon publication via git.
\section{Acknowledgments}
IK would like to thank Prof. Dr. Alessio Gagliardi for his support and funding. 

\bibliographystyle{unsrtnat}
\bibliography{bibliography}
\end{document}